\ifdefined\XeTeXversion\else\pdfoutput=1\fi % arXiv: force pdflatex (PDF figures); skipped under local XeTeX build
\documentclass{article}

\PassOptionsToPackage{numbers,sort&compress}{natbib}
\usepackage[dblblindworkshop,final]{neurips_2026}
\providecommand{\workshoptitle}[1]{}% fallback for arXiv HTML (LaTeXML) when the style file is not loaded
\usepackage[utf8]{inputenc}
\usepackage[T1]{fontenc}
\usepackage{amsmath,amssymb,amsfonts}
\usepackage{graphicx}
\usepackage{booktabs}
\usepackage{array}
\usepackage{microtype}
\usepackage{xcolor}
\usepackage{hyperref}
\usepackage{url}
\usepackage{fancyvrb}
\usepackage{float}
\usepackage{placeins}

\title{LLMDP-U: Compiling LLM Reasoning into Persistent Time-Series Anomaly Detectors}
\workshoptitle{TS-LIMITS @ NeurIPS 2026}
\newif\ifhtmlbuild\htmlbuildfalse
\ifcsname iflatexml\endcsname\htmlbuildtrue\fi
\ifcsname LaTeXML\endcsname\htmlbuildtrue\fi
\ifhtmlbuild
\author{%
  Ziqi Zhu$^{1}$, Guanghui Wang$^{1}$, Zhihao Lin$^{1}$, Hao Huang$^{1}$, Bing Zhu$^{2}$, Ziyuan Li$^{2}$, Yingli Liu$^{2}$, Zhendong Bei$^{2}$, Peiyang He$^{1}$\\
  $^{1}$Amazon Web Services\quad $^{2}$HSBC Holdings Plc.%
}
\else
\author{%
  Ziqi Zhu$^{1}$\;\;
  Guanghui Wang$^{1}$\;\;
  Zhihao Lin$^{1}$\;\;
  Hao Huang$^{1}$\;\;
  Bing Zhu$^{2}$\;\;
  Ziyuan Li$^{2}$\\
  \textbf{Yingli Liu}$^{2}$\;\;
  \textbf{Zhendong Bei}$^{2}$\;\;
  \textbf{Peiyang He}$^{1}$\\[0.4em]
  $^{1}$Amazon Web Services\quad $^{2}$HSBC Holdings Plc.%
}
\fi

\begin{document}
\maketitle

\begin{abstract}
Large language models (LLMs) can adapt anomaly detection to heterogeneous time series, but recent LLM-based detectors keep the model in the scoring loop, coupling score production to repeated context construction and model inference. We introduce LLMDP-U, which uses an LLM as a detector compiler: from a statistical profile of a reference prefix and a numerical interface, it generates and validates a series-specific Python program that emits multiple continuous anomaly scores. The retained program then executes without further LLM calls, and a fixed label-free rank fusion produces the final score. Evaluated offline and transductively on TSB-AD-U Eval-350, Opus-compiled programs achieve $0.5498$ Average VUS-PR, a $+0.0500$ gain over a no-LLM Canonical Program and the third-highest result on the leaderboard. Performance increases from Haiku to Sonnet to Opus under a shared protocol, while a matched-size exhaustive primitive bank does not reproduce the Opus gain. An audit of 1,194 programs reveals recurring profile-conditioned activity, persistence, and value-support mechanisms. Together, these results establish detector programming as a third design point between fixed numerical detectors and recurring foundation-model inference: adaptation is compiled into a persistent, inspectable artifact, while score execution remains numerical.
\end{abstract}

\section{Introduction}\label{sec:introduction}

Time-series anomaly detection (TSAD) requires different detector biases across series, yet selecting those biases without anomaly labels remains difficult. A sudden level shift, a broken seasonal pattern, and a novel subsequence call for different evidence. This diversity has produced a collection of statistical, geometric, forecasting, and reconstruction-based detectors, with no single bias dominating every series \citep{Liu24-TSBAD}.

Existing TSAD systems either fix detector biases in advance or learn transferable representations through time-series pretraining and target-stage adaptation \citep{Liu24-TSBAD,Lan25-TimeRCD,Ekambaram25-TSPulse,Dutta26-CHARM}. This leaves an important design space between fixed detector pools and learned models: constructing series-specific detection logic without anomaly labels or per-series model training.

Large language models (LLMs) offer flexible, series-specific adaptation, but recent LLM-based detectors place the model inside anomaly inference. These systems present values, windows, or plots to a language or vision-language model and ask it to identify anomalous regions \citep{Alnegheimish24-SigLLM,Liu24-LLMAD,Zhou24-AnomLLM}. This couples score production to repeated context construction and model invocation. We ask whether series-specific adaptation can instead be compiled once and retained as executable detection logic.

We introduce \textbf{LLM} \textbf{D}etector \textbf{P}rogramming for \textbf{U}nivariate Time Series (\textbf{LLMDP-U}), which moves this adaptation into compilation. For each series, the compiler receives a statistical profile of a reference prefix and an interface to a predefined numerical library, then emits a validated Python program. The program may invoke library operators or synthesize additional continuous anomaly scores with the scientific Python stack. Its output is a continuous detector bank $\mathbf{D}\in\mathbb{R}^{T\times M}$.

A fixed label-free fusion stage maps this bank to the final anomaly score through tie-aware ranks, PostShare weighting, and global top-$\lceil\sqrt{M}\rceil$ mean aggregation. LLMDP-U performs per-series adaptation at compilation time, leaves behind a persistent and inspectable numerical detector bank, and then exits the scoring path.

We evaluate LLMDP-U on the univariate track of TSB-AD (TSB-AD-U) under its official protocol. On Eval-350, Opus-compiled programs improve Average VUS-PR by $+0.0500$ over the no-LLM Canonical Program and achieve $0.5498$, ranking third on the leaderboard without training or fine-tuning a time-series model. Under a shared development protocol, end-to-end performance rises from Haiku to Sonnet to Opus, while instantiating all supplied primitives at a comparable bank size does not reproduce the Opus gain. A runtime provenance audit of 41,735 emitted columns further shows that Opus produces a broad numerical repertoire: $34.4\%$ are compiler-written detectors rather than direct library calls, and the audit identifies recurring profile-conditioned activity-rate, persistence, and value-support mechanisms within this subset. Together, these results establish detector programming as persistent per-series adaptation: the LLM performs adaptation at compilation time, leaves behind an executable detector system, and exits the scoring path.

\section{Related Work}\label{sec:related}

\textbf{Time-series anomaly detection.} Statistical and geometric methods such as Sub-PCA, Matrix Profile, and KShapeAD remain competitive alongside neural approaches including OmniAnomaly, USAD, and Anomaly Transformer \citep{Liu24-TSBAD,Yeh16-MP,Paparrizos15-kShape,Su19-OmniAnomaly,Audibert20-USAD,Xu22-AnomTransformer}. TSB-AD evaluates these methods under a unified protocol with VUS-PR as its primary metric \citep{Liu24-TSBAD}.

\textbf{Pretrained time-series models.} Chronos tokenizes real-valued sequences for zero-shot forecasting, while ChronosAD adapts its representations for supervised anomaly detection \citep{Ansari24-Chronos,Khan26-ChronosAD}. Time-RCD, TSPulse, and CHARM target transferable zero-shot or fine-tuned detection \citep{Lan25-TimeRCD,Ekambaram25-TSPulse,Dutta26-CHARM}.

\textbf{LLMs for anomaly detection.} SigLLM, LLMAD, AnomLLM, and related work ask an LLM to return anomaly labels or intervals from values or windows \citep{Alnegheimish24-SigLLM,Liu24-LLMAD,Zhou24-AnomLLM,Dong24-LLMTSAD}. Later systems add de-seasonalization, index-aware prompts, visual representations, learned reasoning objectives, or specialized numerical agents \citep{Park25-Delving,Xu25-VisualTimeAnomaly,He26-VLM4TS,Liu25-MLLM4TS,Zhou26-TinyTrusted,Zhang26-AnomSeer,Tao26-AnomaMind,Kang26-SAGE}. These methods retain a language or vision-language model in anomaly inference; LLMDP-U moves adaptation before score execution.

\textbf{Program synthesis for detection.} Code models synthesize executable functions and can revise programs from execution feedback \citep{Chen21-HumanEval,Yang24-SWEagent}. Selective ensembles such as SELECT and LSCP operate over predefined detector pools, whereas LLMDP-U compiles the series-specific detectors themselves \citep{Rayana15-SELECT,Zhao19-LSCP}. Program synthesis offers a path from language-model reasoning to executable anomaly-detection logic: ARGOS generates deployable Python rules through supervised feedback, while LLM-assisted rule learning distills labeled judgments into deterministic logic \citep{Gu25-Argos,Zhang26-RuleLearning}. LLMDP-U turns program synthesis from rule generation into application-time label-free detector construction: for each series, it compiles a reference-prefix profile into multiple continuous scoring functions and leaves final aggregation to one fixed numerical rule.

\section{Method}\label{sec:method}

\subsection{Problem Setting and Overview}\label{sec:overview}

Let $\mathbf{x}=(x_1,\ldots,x_T)$ be a univariate time series and let $t_0$ denote the boundary of the reference prefix provided by the benchmark. At per-series compilation and score-execution time, the compiler, retained program, and fusion rule receive no target-series anomaly labels. The goal is to produce a continuous anomaly score $\mathbf{s}\in\mathbb{R}^T$ in two stages:

\begin{enumerate}
  \item \textbf{Compilation.} A statistical profile of $\mathbf{x}_{1:t_0}$ is converted into a prompt. The LLM then writes a Python detector program for the series.
  \item \textbf{Score execution.} The generated program runs over $\mathbf{x}$ and returns a bank of continuous detector responses. A fixed label-free fusion rule converts this bank into $\mathbf{s}$.
\end{enumerate}

\begin{figure}[t]
\centering
\includegraphics[width=\textwidth,trim=15 34 17 36,clip]{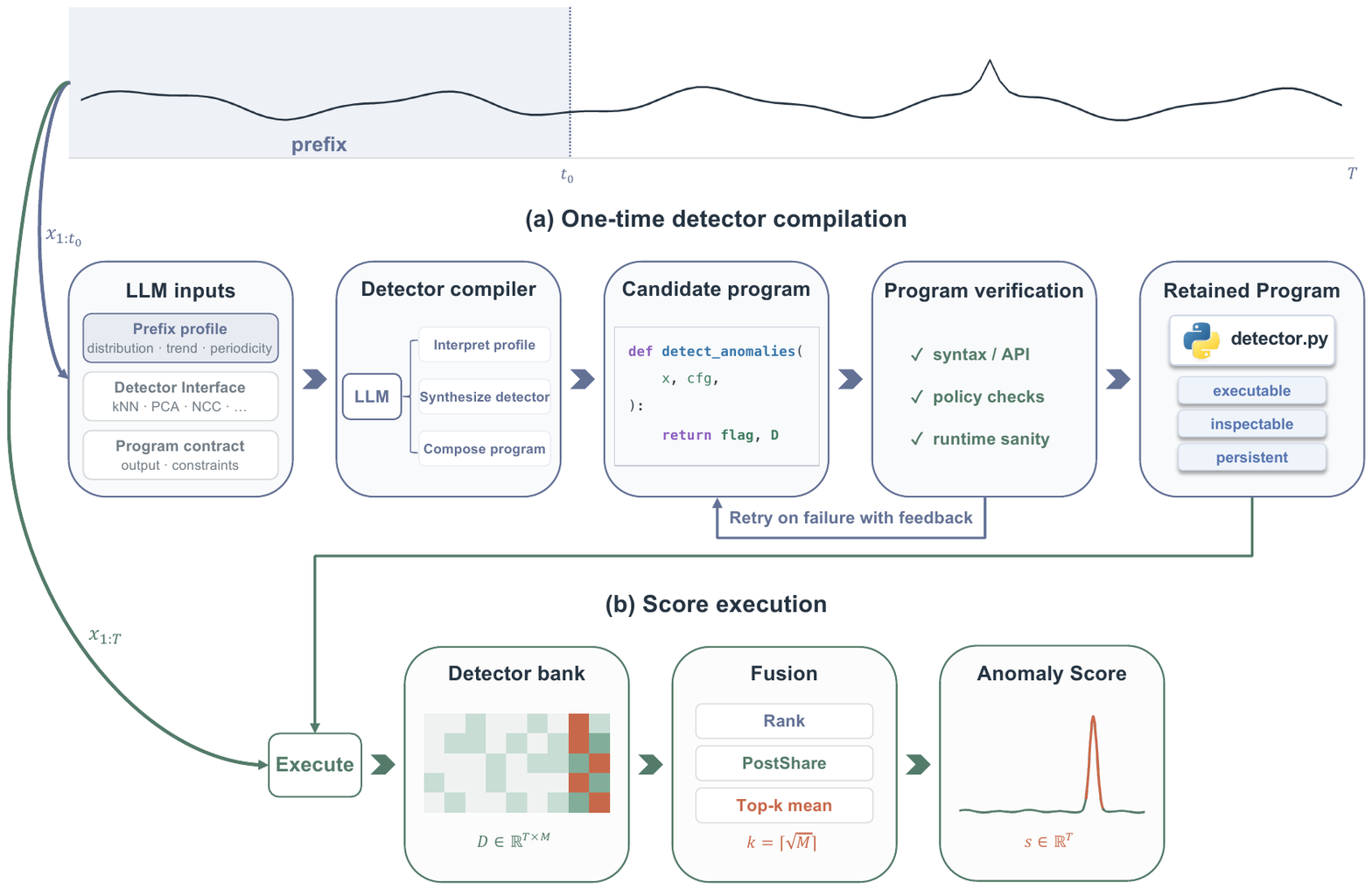}
\vspace{-12pt}
\caption{LLMDP-U compiles a detector from the prefix and executes it on the complete series. The prefix is summarized into a statistical profile that, together with the detector contract and \texttt{shape\_lib}, guides an LLM to produce a validated Python detector. The retained program and complete unlabeled series produce a detector bank $\mathbf{D}$. Tie-aware rank normalization, PostShare weighting, and global top-$\lceil\sqrt{M}\rceil$ pooling yield anomaly score $\mathbf{s}$.}
\label{fig:overview}
\end{figure}

The LLM synthesizes series-specific logic; the scientific Python stack executes it. The compiler sees only the reference-prefix profile, whereas the retained program and fusion stage may use the complete unlabeled series. LLMDP-U is therefore offline and transductive throughout score execution, rather than causal or streaming. Figure~\ref{fig:overview} summarizes the separation between one-time detector compilation and subsequent numerical score execution.

\subsection{Prefix Profiling}\label{sec:profiling}

The compiler summarizes the benchmark-provided prefix in a fixed-schema JSON profile containing marginal statistics, robust-STL trend and seasonal descriptors, FFT periods, autocorrelation lags, change-point segments, and multi-scale candidate windows. The LLM receives this profile rather than the raw samples; the complete series is accessed only when the retained program is executed.

\subsection{Detector-Program Synthesis}\label{sec:synthesis}

The LLM receives the profile, the detector interface, and a code-generation contract. It writes

\begin{Verbatim}[fontsize=\small]
detect_anomalies(series, config) -> (sanity_flag, detector_bank)
\end{Verbatim}

where \texttt{detector\_bank} is a finite $T\times M$ matrix

\begin{equation*}
\mathbf{D}=[\mathbf{d}_1,\ldots,\mathbf{d}_M]\in\mathbb{R}^{T\times M}.
\end{equation*}

Each column is a named continuous anomaly score. The program contract requires a finite bank of separate continuous scores, forbids internal thresholding or voting, and leaves final aggregation to the fixed downstream fusion rule. Each column expresses a distinct anomaly hypothesis while preserving its continuous response. This separation lets the compiler construct heterogeneous evidence while one fixed numerical rule aggregates it consistently across series; the retained bank also exposes every component score for inspection.

The fixed \texttt{shape\_lib} interface exposes six core subsequence primitives: matrix-profile discord, dictionary k-nearest-neighbor distance, template normalized cross-correlation, subsequence PCA reconstruction, cycle residual, and shape changepoint. It standardizes block-wise window extraction, reference-prefix calibration where applicable, projection of window scores back to timestamps, and length-aware execution. The compiler may invoke these primitives or synthesize additional continuous scores using the allowed scientific Python stack.

Before retention, validation checks the function signature, import allowlist, forbidden calls, output shape, and numerical validity. A lightweight runtime test executes the program on spiked and constant series, using the auxiliary sanity flag to reject non-responsive or over-triggering outputs. Failed generations receive validation feedback and may be regenerated. The flag is discarded after validation; benchmark scoring uses only the continuous detector bank. Once retained, the source is stored as the series-specific detector artifact. Score execution runs this fixed program on the complete series to obtain $\mathbf{D}$, without calling the LLM.

\subsection{Label-Free Detector-Bank Fusion}\label{sec:fusion}

Generated programs emit variable-size detector banks whose columns differ in scale and tail behavior. LLMDP-U maps every bank to one anomaly score using the fixed, label-free fusion rule.

\textbf{Tie-aware ranks.} Each detector column is independently converted to percentile ranks, removing scale differences while preserving anomaly order. Equal responses receive the same average rank:

\begin{equation*}
r_{t,j}
=
\frac{\operatorname{rank}_{\mathrm{avg}}(D_{t,j})-1}{T-1}.
\end{equation*}

This produces $\mathbf{R}\in[0,1]^{T\times M}$.

\textbf{PostShare weighting.} PostShare favors detectors whose above-reference response is concentrated after the prefix boundary. For detector $j$, let

\begin{equation*}
\hat z_{t,j}
=
\frac{D_{t,j}-\mu_j}{\sigma_j+\epsilon},
\qquad
\tau_j
=
Q_{0.99}\!\left(\hat z_{1:t_0,j}\right),
\end{equation*}

where $\mu_j$ and $\sigma_j$ are the median and scaled MAD of $D_{1:t_0,j}$, respectively. We then define

\begin{equation*}
e_{t,j}
=
\max(\hat z_{t,j}-\tau_j,0),
\qquad
q_j
=
\frac{\sum_{t>t_0}e_{t,j}}
{\sum_{t=1}^{T}e_{t,j}+\epsilon},
\qquad
w_j=1+\alpha q_j .
\end{equation*}

Here, $w_j$ is the PostShare weight for detector $j$, and $\alpha$ controls its strength. The weights are estimated from $\mathbf{D}$ and applied to the rank matrix $\mathbf{R}$. PostShare reads no anomaly labels, although its use of the complete score sequence makes the fusion transductive.

\textbf{Aggregation.} At each timestamp, LLMDP-U averages the $k=\lceil\sqrt{M}\rceil$ strongest weighted ranks:

\begin{equation*}
s_t
=
\frac{1}{k}
\sum_{j\in\operatorname{TopK}(\{w_jr_{t,j}\}_{j=1}^{M},k)}
w_jr_{t,j},
\qquad
k=\lceil\sqrt{M}\rceil .
\end{equation*}

The same rule is applied to every series. The output $\mathbf{s}$ remains continuous and requires no task-specific decision threshold.

\section{Experiments}\label{sec:experiments}

\subsection{Benchmark and Evaluation}\label{sec:setup}

\textbf{Benchmark.} We evaluate on the univariate track of TSB-AD (TSB-AD-U) \citep{Liu24-TSBAD}, whose primary metric is Average VUS-PR. The official leaderboard result-file snapshot used for comparison was collected on September 3, 2026 \citep{TSBADLeaderboard2026}. TSB-AD-U provides a 48-series tuning split for method development and a 350-series evaluation split for final evaluation. Eval-350 spans all 23 source datasets and nine application domains, including industrial monitoring, web services, and healthcare. Each series includes a complete univariate signal, a prefix boundary, and point-level anomaly labels. LLMDP-U receives only the signal and prefix boundary.

\textbf{Evaluation.} We follow the official TSB-AD evaluation protocol. For each series, the tolerance window is estimated using the benchmark's window-selection procedure, and VUS-PR and VUS-ROC are computed with its reference implementation.

Unless otherwise stated, values shown as mean $\pm$ SD denote the mean and sample standard deviation across three compilation runs. 95\% percentile bootstrap confidence intervals (CIs) for mean paired differences were estimated using 10,000 nonparametric bootstrap resamples at the series level. For conditions evaluated in three compilations, per-series scores were averaged across compilations before paired differences and CIs were calculated.

\subsection{Main Results}\label{sec:main-results}

LLMDP-U achieves $0.5498\pm0.0023$ Average VUS-PR on Eval-350, ranking third on the collected leaderboard. The two higher VUS-PR entries use pretrained time-series models with target-stage fine-tuning, whereas LLMDP-U trains or fine-tunes no time-series model. The primary configuration uses Claude Opus 5; its synthesis prompt, aggregation rule, and PostShare $\alpha=0.50$ are selected exclusively on Tuning-48 and frozen for Eval-350. Compiler configuration and validation details appear in Appendix~\ref{app:reproducibility}, per-dataset results in Appendix~\ref{app:per-dataset}, reliability and runtime results in Appendix~\ref{app:runtime}, and the complete fusion-selection grid in Appendix~\ref{app:fusion-selection}. Table~\ref{tab:main-results} compares LLMDP-U with leading methods reported in this TSB-AD-U leaderboard snapshot \citep{TSBADLeaderboard2026}.

\begin{table}[t]
\centering
\caption{Performance on TSB-AD-U Eval-350. Baseline values are unweighted means over Eval-350 in the leaderboard snapshot~\cite{TSBADLeaderboard2026}; LLMDP-U is scored offline on the complete unlabeled series (Section~\ref{sec:overview}). TS-pretrained denotes time-series pretraining; ``--'' denotes an unreported metric.}
\label{tab:main-results}
\small
\setlength{\tabcolsep}{2.4pt}
\begin{tabular}{lccc}
\toprule
Method & VUS-PR & VUS-ROC & TS-pretrained \\
\midrule
Time-RCD+MAFT (FT) & 0.5856 & 0.9195 & $\checkmark$ \\
TSPulse (FT) & 0.5516 & -- & $\checkmark$ \\
\textbf{LLMDP-U (Opus 5)} & \textbf{$0.5498\pm0.0023$} & \textbf{$0.9183\pm0.0026$} & $\times$ \\
Time-RCD & 0.5224 & 0.8711 & $\checkmark$ \\
CHARM & 0.5011 & -- & $\checkmark$ \\
TSPulse (ZS) & 0.4801 & -- & $\checkmark$ \\
StreamVAE & 0.4508 & -- & $\times$ \\
MMPAD & 0.4399 & 0.7873 & $\times$ \\
Sub-PCA & 0.4234 & -- & $\times$ \\
KShapeAD & 0.4008 & -- & $\times$ \\
xLSTMAD & 0.3983 & 0.8291 & $\times$ \\
\bottomrule
\end{tabular}
\end{table}

\subsection{Controlled Compiler Comparisons}\label{sec:compiler-ablation}

The Opus advantage is preserved under a shared final-fusion coefficient and is not reproduced by a matched-size exhaustive primitive bank. Table~\ref{tab:compiler-ablation} reports this shared-fusion control alongside the comparison using each configuration's Tuning-48-selected PostShare coefficient. All LLM configurations use the same profiler, synthesis prompt, program contract, aggregation family, evaluator, Tuning-48 split, and candidate PostShare grid. The deterministic controls retain the same reference-prefix profile, profiler-derived temporal scales, numerical stack, fusion family, and evaluator, but replace LLM synthesis. The Canonical Program uses a deterministic recipe combining fixed robust point and residual scores with core \texttt{shape\_lib} primitives at every eligible profiler-derived scale. The Exhaustive \texttt{shape\_lib} control mechanically instantiates all six supplied primitives at every eligible scale, without series-specific synthesis or semantic routing.

\begin{table}[t]
\centering
\caption{Controlled compiler comparisons on Eval-350. Panel A uses Tuning-48-selected PostShare coefficients; Panel B applies the primary configuration's $\alpha=0.50$ to every detector bank. Within each panel, $\Delta$ and 95\% CIs are paired against the Canonical Program.}
\label{tab:compiler-ablation}
\renewcommand{\arraystretch}{0.90}
\small
\setlength{\tabcolsep}{2.0pt}
\begin{tabular*}{\textwidth}{@{\extracolsep{\fill}}lccccc}
\toprule
Experiment & $\alpha$ & Bank size & VUS-PR $\uparrow$ & $\Delta$ & 95\% CI \\
\midrule
\multicolumn{6}{l}{\textit{Panel A: Tuning-48-selected PostShare coefficients}} \\
Canonical Program & 0.00 & 21.52 & 0.4998 & -- & -- \\
Exhaustive \texttt{shape\_lib} & 0.25 & 35.13 & 0.5016 & $+0.0018$ & $[-0.0144,+0.0178]$ \\
LLMDP-U (Haiku 4.5) & 0.00 & 23.19 & $0.4881\pm0.0030$ & $-0.0117$ & $[-0.0180,-0.0061]$ \\
LLMDP-U (Sonnet 5) & 0.25 & 22.38 & $0.5130\pm0.0071$ & $+0.0132$ & $[-0.0003,+0.0265]$ \\
\bfseries\boldmath LLMDP-U (Opus 5) & \bfseries\boldmath 0.50 & \bfseries\boldmath 34.90 & \bfseries\boldmath $0.5498\pm0.0023$ & \bfseries\boldmath $+0.0500$ & \bfseries\boldmath $[+0.0344,+0.0656]$ \\
\midrule
\multicolumn{6}{l}{\textit{Panel B: Shared final-fusion coefficient, $\alpha=0.50$}} \\
Canonical Program & 0.50 & 21.52 & 0.5046 & -- & -- \\
Exhaustive \texttt{shape\_lib} & 0.50 & 35.13 & 0.5011 & $-0.0035$ & $[-0.0172,+0.0101]$ \\
LLMDP-U (Haiku 4.5) & 0.50 & 23.19 & $0.4959\pm0.0034$ & $-0.0087$ & $[-0.0148,-0.0031]$ \\
LLMDP-U (Sonnet 5) & 0.50 & 22.38 & $0.5115\pm0.0048$ & $+0.0069$ & $[-0.0039,+0.0178]$ \\
\bfseries\boldmath LLMDP-U (Opus 5) & \bfseries\boldmath 0.50 & \bfseries\boldmath 34.90 & \bfseries\boldmath $0.5498\pm0.0023$ & \bfseries\boldmath $+0.0452$ & \bfseries\boldmath $[+0.0321,+0.0589]$ \\
\bottomrule
\end{tabular*}
\end{table}

Under Panel A's selected-coefficient protocol, Opus improves Average VUS-PR by $+0.0500$ over the Canonical Program, with a paired-bootstrap 95\% CI of $[+0.0344,+0.0656]$. Haiku's paired interval lies below zero, Sonnet's narrowly crosses zero, and Opus's lies above zero.

The Exhaustive \texttt{shape\_lib} control closely matches the Opus bank size ($35.13$ versus $34.90$ columns per series) yet achieves $0.5016$ Average VUS-PR. Thus, bank size and exhaustive coverage of the supplied primitives alone do not explain the Opus result.

Panel B applies the primary configuration's Tuning-48-selected $\alpha=0.50$ to every detector bank. Under this shared final-fusion rule, Opus exceeds the Canonical Program by $+0.0452$ Average VUS-PR, with a paired-bootstrap 95\% CI of $[+0.0321,+0.0589]$. Performance also increases from Haiku to Sonnet to Opus ($0.4959$, $0.5115$, and $0.5498$), showing that the compiler ordering is not an artifact of assigning different PostShare coefficients across banks.

\subsection{Compiler-Stack Ablation}\label{sec:pipeline-ablation}

The detector-oriented scaffold, rather than prefix profiling alone, produces the dominant gain on Tuning-48. Profiling reduces mean input tokens to $11.3\%$ of the raw-prefix condition with little change in VUS-PR, whereas adding the detector interface and program contract improves VUS-PR by $+0.1752$. Table~\ref{tab:pipeline-ablation} traces this compiler stack under identical downstream fusion.

\begin{table}[t]
\centering
\caption{Compiler-stack ablation on Tuning-48. Each $\Delta$ compares the current experiment with the preceding compiler stage.}
\label{tab:pipeline-ablation}
\renewcommand{\arraystretch}{0.90}
\small
\setlength{\tabcolsep}{3.0pt}
\begin{tabular}{@{}lccc@{}}
\toprule
Experiment & VUS-PR $\uparrow$ & $\Delta$ & 95\% CI \\
\midrule
Raw Prefix & $0.3835\pm0.0229$ & -- & -- \\
Profile Only & $0.3894\pm0.0118$ & $+0.0059$ & $[-0.0572,+0.0717]$ \\
\bfseries\boldmath LLMDP-U & \bfseries\boldmath $0.5646\pm0.0144$ & \bfseries\boldmath $+0.1752$ & \bfseries\boldmath $[+0.0787,+0.2753]$ \\
\bottomrule
\end{tabular}
\end{table}

\subsection{What the Stronger Compiler Writes}\label{sec:specialist-inspection}

Opus does not merely route among the supplied numerical primitives. Across three formal compilations on Tuning-48 and three on Eval-350, runtime metadata records 41,735 detector columns from 1,194 retained programs: 25,925 ($62.1\%$) directly invoke a supplied \texttt{shape\_lib} primitive, 1,451 ($3.5\%$) fuse or summarize shape columns, and 14,359 ($34.4\%$) are compiler-written detectors rather than direct library calls. Re-fused alone, neither provenance subset recovers the full bank: $0.4844$ for the shape-only and $0.3628$ for the compiler-only subset (Appendix~\ref{app:column-provenance}).

The compiler-written detectors span general-purpose point, change, residual, seasonal, and local-scale evidence, alongside recurring specialists tailored to distinctive prefix regimes: activity-rate and persistence for background-dominated event processes, and value-support specialists (Appendix~\ref{app:value-support}). Together, they show how detector programming turns each reference-prefix profile into series-specific executable evidence that the fixed fusion rule scores without further LLM inference (profile-to-detector statistics in Appendix~\ref{app:profile-conditioning}).

\textbf{Activity and persistence specialists.} Series 827 (Exathlon 15) has a zero-dominated reference prefix ($80.0\%$). Across three independent Opus compilations, generated programs repeatedly construct local activity-rate and nonbackground run-length variants. We standardize these mechanisms as Occupancy and nonmodal run-length (NMRL), respectively; Appendix~\ref{app:specialist-calibration} gives the complete definitions. Table~\ref{tab:series827-mechanisms} compares them with matched controls.

\begin{table}[t]
\centering
\caption{Series 827 mechanism comparison. Occupancy matches two local-activity controls, while NMRL improves over unconditional dwell. A checkmark identifies standardized mechanisms inspired by recurring Opus-generated variants.}
\label{tab:series827-mechanisms}
\renewcommand{\arraystretch}{0.90}
\small
\setlength{\tabcolsep}{5.0pt}
\begin{tabular}{llcc}
\toprule
Signal & Score & LLMDP-U-inspired & VUS-PR \\
\midrule
Persistence & Unconditional dwell & -- & 0.5389 \\
 & \textbf{NMRL} & \textbf{$\checkmark$} & \textbf{0.8648} \\
\midrule
\bfseries\boldmath Local activity & \bfseries\boldmath Occupancy & \bfseries\boldmath $\checkmark$ & \bfseries\boldmath 0.9962 \\
 & Raw rolling mean & -- & 0.9977 \\
 & Activity intensity & -- & 0.9980 \\
\bottomrule
\end{tabular}
\end{table}

Occupancy reaches $0.9962$ VUS-PR, on par with raw rolling mean ($0.9977$) and activity intensity ($0.9980$): on Series 827, sustained local activity is the informative signal. NMRL isolates nonbackground-episode persistence and reaches $0.8648$, versus $0.5389$ for unconditional dwell. The persistence mechanism extends beyond Series 827: a prefix-only regime rule distilled a posteriori from the generated programs selects 17 series across seven datasets and four domains, where NMRL improves over unconditional dwell by $+0.1247$ mean VUS-PR. A recurring compiler-written mechanism thus survives standardization beyond the motivating case.

\section{Discussion}\label{sec:discussion}

\textbf{Detector programming separates adaptation from execution.} LLMDP-U performs profile-conditioned synthesis during compilation and stores its result as an executable detector program. Subsequent score computation is numerical, inspectable, and independently profileable. The retained programs carry over to later segments of the same series: executed on the prefix and only the late half of each series, Opus programs retain $+0.057$ over the Canonical Program, against $+0.061$ under full-series execution (Appendix~\ref{app:segment-reuse}). The controls of Section~\ref{sec:compiler-ablation} and Appendix~\ref{app:column-provenance} locate the gain in the composition of library and compiler-written columns rather than in bank size, fusion coefficients, or primitive coverage, and performance increases from Haiku to Sonnet to Opus. This suggests a broader systems design principle for constrained time-series learning: foundation-model reasoning can be retained as an artifact rather than invoked at every scoring step.

\textbf{Limitations and future work.} The current instantiation assumes a reference prefix, uses offline transductive fusion, targets univariate series, and is evaluated on a single benchmark family. Compilation takes a median $113.0$\,s of LLM generation per series and each scoring pass $23.0$\,s of numerical execution (Appendix~\ref{app:runtime}). The modular interface, program contract, and validator provide explicit enforcement points for causal operators, runtime and bank-size budgets, and scenario-specific tests. Future work will develop low-latency, online, and multivariate variants and reusable programs across related series, domains, and sensors.

\section{Conclusion}\label{sec:conclusion}

LLMDP-U recasts an LLM from an anomaly judge into a detector compiler. On Eval-350, the resulting programs outperform a matched no-LLM Canonical Program, compete with leading pretrained methods, and retain a gain that a matched-size exhaustive primitive bank does not reproduce. Provenance analysis further reveals recurring profile-conditioned mechanisms beyond direct library calls. The result is a persistent detector artifact that preserves adaptive reasoning while removing the LLM from numerical execution.

\clearpage
\bibliographystyle{plainnat}
\bibliography{references}

\clearpage
\appendix
\setcounter{figure}{0}
\setcounter{table}{0}
\renewcommand{\thefigure}{A.\arabic{figure}}
\renewcommand{\thetable}{A.\arabic{table}}
\renewcommand{\theHfigure}{appendix.\arabic{figure}}
\renewcommand{\theHtable}{appendix.\arabic{table}}
\section{Additional Experimental Details}

\subsection{Compilation and Reproducibility Details}\label{app:reproducibility}

Each series is compiled from its benchmark-provided reference prefix without raw samples or anomaly labels. The prompt contains a prefix-profile JSON object, numerical detector interface, and program contract, and requests a \texttt{CONFIG} dictionary and

\begin{Verbatim}[fontsize=\small]
detect_anomalies(series, config) -> (sanity_flag, detector_bank)
\end{Verbatim}

where \texttt{detector\_bank} contains separate continuous detector columns and \texttt{sanity\_flag} is used only during validation.

\textbf{Profile schema.} The prefix profile records marginal and robust distribution statistics, robust-STL trend and seasonal descriptors, FFT and autocorrelation periods, change-point segments, and a recurrence-derived candidate-window grid. Numeric prefix length and candidate scales are included in the prompt; the complete series is accessed only after a program has been retained. The prompt carries no dataset or series identifiers, anomaly labels, or raw samples; the profile is the compiler's only series-specific input.

\textbf{Generation and validation.} The primary compiler is Claude Opus 5 with adaptive reasoning at high effort. Retained programs execute in Python 3.12 under the documented scientific Python allowlist. Generated code may not perform file access, subprocess execution, dynamic code execution, ML training, internal voting, or detector thresholding. Validation checks syntax, function presence, imports, forbidden operations, execution, output length, and numerical detector-bank validity. It also runs the auxiliary sanity flag on a synthetic spike series and a constant series. Invalid generations receive the code and validation error as feedback, for at most ten total generation attempts. Validation enforces a 60-second budget on the sanity checks and a 600-second budget on full-series execution; no bank-size cap is imposed.

\textbf{Numerical interface and controls.} The fixed \texttt{shape\_lib} interface provides matrix-profile discord, dictionary k-nearest-neighbor distance, template normalized cross-correlation, subsequence PCA reconstruction, cycle residual, and shape changepoint. The Canonical Program replaces compilation with a fixed heterogeneous bank of robust point, residual, seasonal, and subsequence scores. The Exhaustive \texttt{shape\_lib} control instead instantiates all six supplied primitives at every eligible profiler-derived scale, without semantic routing. Raw Prefix and Profile Only (Table~\ref{tab:pipeline-ablation}) prompt the same compiler to write a detector program from the serialized reference prefix and from its numeric profile, respectively, without the \texttt{shape\_lib} interface or program contract.

\subsection{Column-Provenance Subsets of the Opus Banks}\label{app:column-provenance}

Each persisted Opus bank on Eval-350 is split by the runtime provenance of its columns (Section~\ref{sec:specialist-inspection}): the \emph{shape-only} subset retains the direct \texttt{shape\_lib} calls and their summaries, and the \emph{compiler-only} subset retains the compiler-written columns. Each subset is re-fused with the frozen rule at $\alpha=0.50$ and compared with the full bank and the Canonical Program under the same coefficient (Table~\ref{tab:column-provenance}). A series whose subset is empty receives its Canonical Program score, so that all arms are compared on the same 350 series. Neither subset recovers the full-bank result.

\begin{table}[ht]
\centering
\caption{Column-provenance subsets of the Opus banks on Eval-350 under shared $\alpha=0.50$ fusion. $\Delta$ and 95\% CIs are paired against the Canonical Program; Opus values are means $\pm$ standard deviation across three runs.}
\label{tab:column-provenance}
\small
\setlength{\tabcolsep}{3.0pt}
\begin{tabular}{@{}lccccc@{}}
\toprule
Experiment & $\alpha$ & Bank size & VUS-PR $\uparrow$ & $\Delta$ & 95\% CI \\
\midrule
Canonical Program & 0.50 & 21.52 & 0.5046 & -- & -- \\
LLMDP-U, shape-only & 0.50 & 22.9 & $0.4844\pm0.0034$ & $-0.0202$ & $[-0.0330,-0.0071]$ \\
LLMDP-U, compiler-only & 0.50 & 12.0 & $0.3628\pm0.0017$ & $-0.1418$ & $[-0.1810,-0.1021]$ \\
LLMDP-U, full bank & 0.50 & 34.90 & $0.5498\pm0.0023$ & $+0.0452$ & $[+0.0321,+0.0589]$ \\
\bottomrule
\end{tabular}
\end{table}

\subsection{Reuse on a Later Segment without Intervening Data}\label{app:segment-reuse}

To test whether a retained program can be reused on data that arrives after compilation, without access to the intervening history, we split the post-prefix region of each Eval-350 series at its midpoint into an early half and a late half of length $L$, and re-execute the retained program on the reference prefix followed only by the late half; the frozen fusion rule ($\alpha=0.50$) is applied to the resulting bank, so neither execution nor fusion observes the omitted early half. The Canonical Program is executed on the same segment from its prefix-derived profile. Concatenating the prefix and the late half creates an artificial discontinuity at the join: windows that straddle it mix prefix values with late-half values, and window-based detectors respond for up to one window length afterwards. We therefore discard the first $B$ points after the join before scoring, with $B=\min(w_{\max},\lfloor L/4\rfloor)$, where $w_{\max}$ is the largest candidate window length in the prefix profile; the cap keeps short late halves evaluable. The reference arm reuses the detector bank saved from the main full-series run, fused as in the main experiment, and is scored on the same late-half positions. VUS-PR is undefined when the evaluated region contains no anomaly, leaving 258 series on which all arms are defined. Table~\ref{tab:segment-reuse} reports the results with and without the seam buffer.

\begin{table}[ht]
\centering
\caption{Reuse on a later segment: late-half Average VUS-PR on the 258 comparable Eval-350 series. Panel A: Opus programs executed on the full series; Panel B: Opus programs re-executed on the prefix and late half only; Panel C: as Panel B, scored without the seam buffer. $\Delta$ and 95\% CIs are paired against the Canonical Program within each panel; Opus values are means $\pm$ standard deviation across three runs.}
\label{tab:segment-reuse}
\small
\begin{tabular}{lcccc}
\toprule
Experiment & $\alpha$ & VUS-PR $\uparrow$ & $\Delta$ & 95\% CI \\
\midrule
\multicolumn{5}{l}{\textit{Panel A: Full-series execution}} \\
Canonical Program & 0.50 & 0.5480 & -- & -- \\
LLMDP-U & 0.50 & $0.6087\pm0.0010$ & $+0.0607$ & $[+0.0433,+0.0787]$ \\
\midrule
\multicolumn{5}{l}{\textit{Panel B: Prefix + late half only}} \\
Canonical Program & 0.50 & 0.5442 & -- & -- \\
LLMDP-U & 0.50 & $0.6011\pm0.0012$ & $+0.0569$ & $[+0.0393,+0.0752]$ \\
\midrule
\multicolumn{5}{l}{\textit{Panel C: Prefix + late half only, no seam buffer}} \\
Canonical Program & 0.50 & 0.5262 & -- & -- \\
LLMDP-U & 0.50 & $0.5829\pm0.0039$ & $+0.0567$ & $[+0.0396,+0.0744]$ \\
\bottomrule
\end{tabular}
\end{table}

\subsection{Activity and Persistence Mechanisms}\label{app:specialist-calibration}

Series 827 spends $80.0\%$ of its reference prefix at zero. Let $P=\{1,\ldots,t_0\}$ denote the reference prefix and $\mathbf{x}_P=(x_t)_{t\in P}$ its observed sequence. We treat zero as background and define

\begin{equation*}
u_t=\mathbf{1}[x_t\neq0].
\end{equation*}

Here, $u_t$ indicates activity. For any time-indexed sequence $v$, let $W_t$ be the boundary-truncated centered window of width $w$, and define its local mean as

\begin{equation*}
m_w(v)_t=\frac{1}{|W_t|}\sum_{i\in W_t}v_i.
\end{equation*}

For statistic $q_t$ and prefix reference $\mathbf{q}_P$, define the robust MAD calibration \citep{Rousseeuw93-MAD}

\begin{equation*}
\mathcal{Z}(q_t\mid \mathbf{q}_P)=
\frac{q_t-\operatorname{med}(\mathbf{q}_P)}
{1.4826\,\operatorname{MAD}(\mathbf{q}_P)+\epsilon}.
\end{equation*}

For rolling statistics, $m_w^P(v)$ denotes the local means recomputed after truncating $v$ at the prefix boundary. Absolute values represent two-sided deviations, while $[\cdot]_+$ retains unusually large values. Define $a_t=|\mathcal{Z}(x_t\mid \mathbf{x}_P)|$.

Let $L_t$ be the length of the maximal constant run of $u$ containing $t$. Multiplication by $u_t$ restricts NMRL to active, nonbackground runs. If $\ell_r$ is the length of run $r$, define

\begin{equation*}
\begin{aligned}
\mathbf{r}_P=
\bigl(\log(1+\ell_r)\bigr)_{r:\,r\text{ is an active run completed within }P},\\
\mathbf{d}_P=
\bigl(\log(1+\ell_r)\bigr)_{r:\,r\text{ is any run completed within }P}.
\end{aligned}
\end{equation*}

\begin{figure}[H]
\centering
\includegraphics[width=0.80\textwidth]{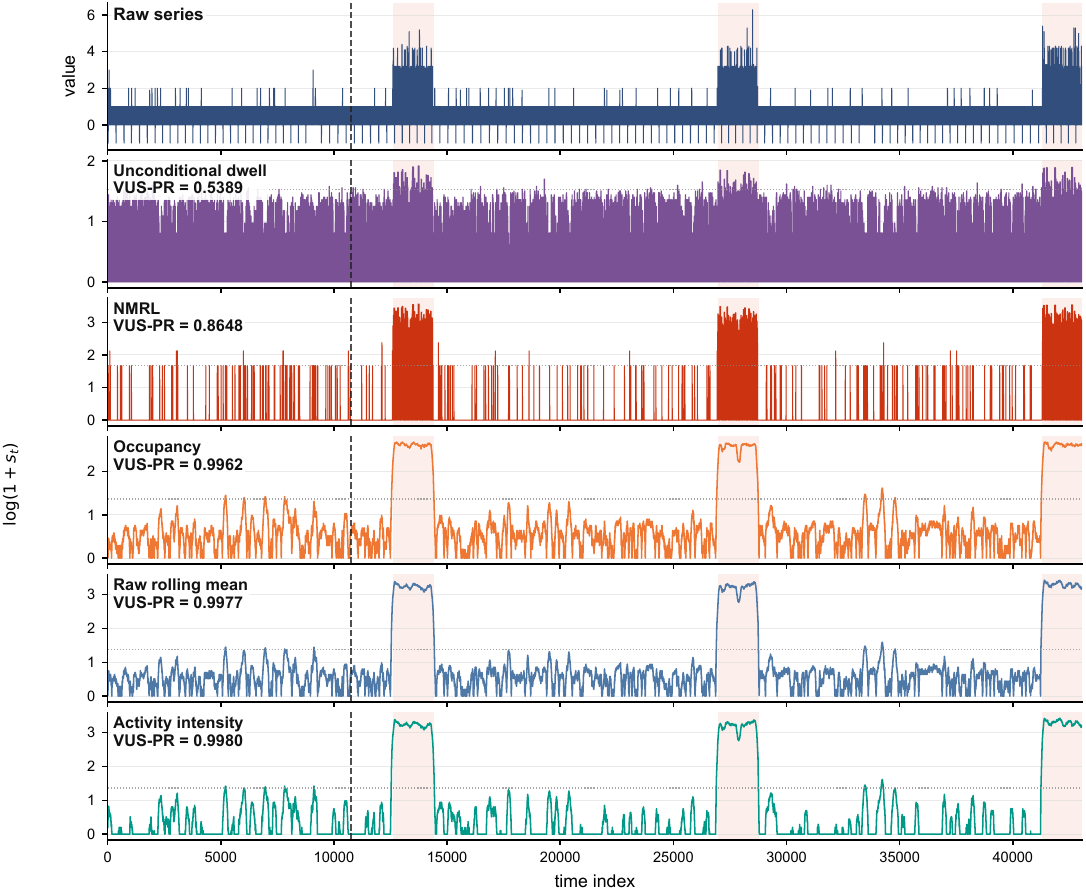}
\caption{Series 827 activity and persistence comparison, including unconditional dwell as the matched persistence control, ordered by VUS-PR. Detector panels show $\log(1+s_t)$. Occupancy and NMRL standardize recurring Opus-generated mechanisms; raw rolling mean and activity intensity are local-activity controls. Red shading marks anomalies; the dashed line marks the prefix boundary.}
\label{fig:827-specialists}
\end{figure}

When $|\mathbf{r}_P|<4$, NMRL is set to zero. Informally, NMRL measures whether the current active episode lasts unusually long relative to active episodes in the prefix, and Occupancy whether the local fraction of nonbackground samples is unusually high relative to the prefix. Table~\ref{tab:activity-persistence} defines the compared scores, and Figure~\ref{fig:827-specialists} shows their responses on Series 827.

\FloatBarrier
\begin{table}[ht]
\centering
\caption{Activity and persistence comparison on Series 827. Unconditional dwell is the matched persistence control; raw rolling mean and activity intensity are local-activity controls. All scores use prefix-only robust calibration, and rolling scores use $w=161$.}
\label{tab:activity-persistence}
\small
\begin{tabular}{lcc}
\toprule
Score & Definition & VUS-PR \\
\midrule
Unconditional dwell & $\lvert\mathcal{Z}(\log(1+L_t)\mid\mathbf{d}_P)\rvert$ & 0.5389 \\
\textbf{NMRL} & \textbf{$u_t\left[\mathcal{Z}(\log(1+L_t)\mid\mathbf{r}_P)\right]_+$} & \textbf{0.8648} \\
\textbf{Occupancy} & \textbf{$\lvert\mathcal{Z}(m_w(u)_t\mid m_w^P(u))\rvert$} & \textbf{0.9962} \\
Raw rolling mean & $\lvert\mathcal{Z}(m_w(x)_t\mid m_w^P(x))\rvert$ & 0.9977 \\
Activity intensity & $\left[\mathcal{Z}(m_w(a)_t\mid m_w^P(a))\right]_+$ & 0.9980 \\
\bottomrule
\end{tabular}
\end{table}
\FloatBarrier

A series enters the exact-modal regime when its reference prefix, rounded to eight decimal places, contains at most 128 distinct values with modal mass of at least $65\%$; the modal value is background and all others are activity. These definitions were standardized post hoc from the generated programs after the main results were obtained: the run-count floor follows the minimum-run fallback used in the programs themselves, and the cardinality and modal-mass gates were set once to favor precision over recall.

The exact-modal regime contains 17 distinct series across seven datasets and four domains. Under the official TSB-AD evaluation, NMRL reaches $0.2882$ mean VUS-PR, compared with $0.1635$ for unconditional dwell, for a mean paired gain of $+0.1247$. A 10,000-replicate paired nonparametric bootstrap over the 17 series gives a 95\% interval of $[+0.0387,+0.2235]$. Table~\ref{tab:nmrl-summary} summarizes the aggregate comparison, and Table~\ref{tab:nmrl-series} reports the per-series results.

\FloatBarrier
\begin{table}[ht]
\centering
\caption{Scoped NMRL comparison in the exact-modal regime using official TSB-AD VUS-PR.}
\label{tab:nmrl-summary}
\small
\setlength{\tabcolsep}{3.5pt}
\begin{tabular}{@{}lccc@{}}
\toprule
Metric & VUS-PR & $\Delta$ & 95\% CI \\
\midrule
Dwell & 0.1635 & -- & -- \\
\textbf{NMRL} & \textbf{0.2882} & \textbf{+0.1247} & \textbf{[+0.0387, +0.2235]} \\
\bottomrule
\end{tabular}
\end{table}
\FloatBarrier

\FloatBarrier
\begin{table}[ht]
\centering
\caption{Per-series official VUS-PR for the exact-modal NMRL comparison.}
\label{tab:nmrl-series}
\small
\setlength{\tabcolsep}{3.5pt}
\begin{tabular}{lcccc}
\toprule
Dataset & Series ID & NMRL & Dwell & $\Delta$ \\
\midrule
Exathlon & 3 & 0.6137 & 0.1055 & +0.5082 \\
Exathlon & 8 & 0.9725 & 0.9713 & +0.0012 \\
Exathlon & 15 & 0.8648 & 0.5389 & +0.3259 \\
IOPS & 6 & 0.1099 & 0.0006 & +0.1093 \\
MSL & 1 & 0.0717 & 0.0717 & +0.0000 \\
MSL & 5 & 0.0383 & 0.0906 & -0.0523 \\
NAB & 3 & 0.1341 & 0.1132 & +0.0209 \\
NAB & 8 & 0.3305 & 0.0967 & +0.2338 \\
NAB & 17 & 0.1147 & 0.0926 & +0.0221 \\
NEK & 1 & 0.4915 & 0.5536 & -0.0621 \\
SMAP & 1 & 0.0185 & 0.0185 & +0.0000 \\
SMAP & 4 & 0.0132 & 0.0132 & +0.0000 \\
SMAP & 8 & 0.3883 & 0.0213 & +0.3670 \\
SMAP & 12 & 0.0149 & 0.0261 & -0.0112 \\
SMAP & 15 & 0.0373 & 0.0375 & -0.0002 \\
SMD & 3 & 0.5939 & 0.0050 & +0.5889 \\
SMD & 11 & 0.0917 & 0.0228 & +0.0689 \\
\bottomrule
\end{tabular}
\end{table}
\FloatBarrier

\subsection{Illustrative Value-Support Cases}\label{app:value-support}

Opus also constructs value-support specialists. Instead of measuring deviation from a global center, these detectors score how far an observation falls from values supported by the reference prefix. We express this recurring idea as Exact Support. Let

\begin{equation*}
z_t=
\frac{x_t-\operatorname{med}(x_{1:t_0})}
{1.4826\,\operatorname{MAD}(x_{1:t_0})+\epsilon},
\qquad
s_t^{\mathrm{support}}
=
\min_{i\le t_0}|z_t-z_i|.
\end{equation*}

Exact Support is a prefix-conditioned nearest-neighbor novelty score \citep{Ramaswamy00-Outliers}. For comparison, let $\mu_1,\mu_2$ be deterministic one-dimensional $k$-means centers fitted on the normalized prefix and define

\begin{equation*}
s_t^{\mathrm{2m}}=\min_{k\in\{1,2\}}|z_t-\mu_k|.
\end{equation*}

\begin{figure}[H]
\centering
\includegraphics[width=0.80\textwidth]{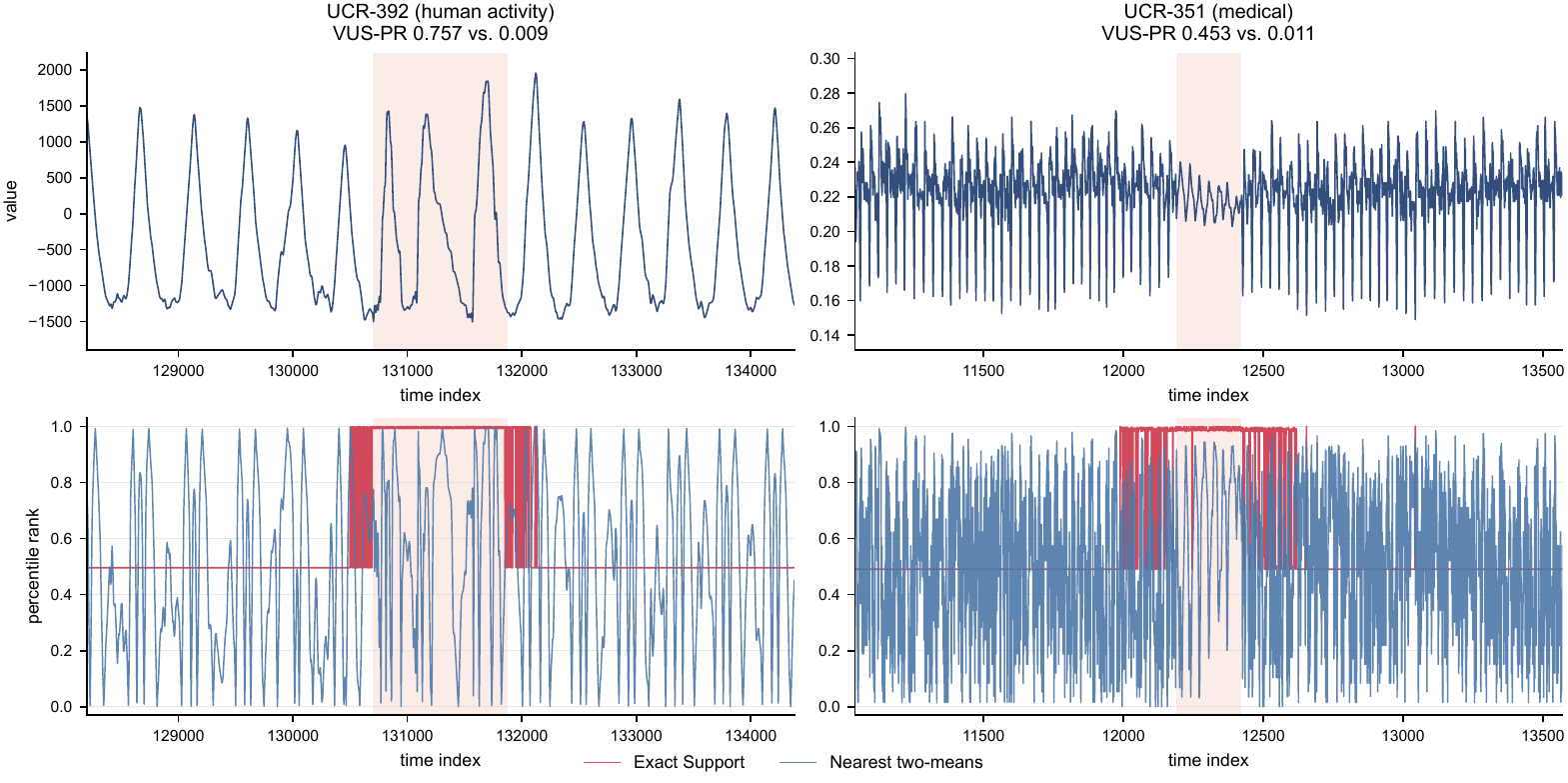}
\caption{Two illustrative value-support cases. Top: anomaly-region zooms for UCR-392 and UCR-351. Bottom: tie-aware percentile ranks for Exact Support and nearest two-means. Red shading marks anomalies.}
\label{fig:value-support-cases}
\end{figure}

UCR-392 and UCR-351 illustrate this mechanism: their anomalous segments introduce values weakly supported by the reference prefix and are detected by Exact Support but missed by nearest two-means. On UCR-392, Exact Support reaches $0.7574$ VUS-PR, versus $0.0093$ for nearest two-means. On UCR-351, it reaches $0.4534$, versus $0.0114$. Figure~\ref{fig:value-support-cases} visualizes the anomaly regions and detector ranks for both cases.

\subsection{Profile-Conditioned Construction in the Audited Programs}\label{app:profile-conditioning}

The prefix profile is the compiler's only series-specific input. To characterize how its fields shape the synthesized detectors, we group the 12,624 compiler-written numerical columns of the 1,050 retained Eval-350 programs (three Opus runs; Section~\ref{sec:specialist-inspection}) into three families by runtime column name---seasonal or cycle residual, level or change-point, and activity-rate or run-length---and report, for each profile condition, the share of programs containing at least one column of the corresponding family (Table~\ref{tab:profile-conditioning}). The analysis is descriptive and was conducted after the main results.

Two profile fields are associated with which detectors are written. Level and change-point detectors appear in $68\%$ of programs whose prefix profile reports no change points and in $95\%$ of those reporting one or more. Activity-rate and run-length detectors appear in $84\%$ of programs whose prefix quantiles collapse ($p_{25}=p_{75}$; 51 programs, the discrete background-dominated regime of Appendix~\ref{app:specialist-calibration}) and in $13\%$ otherwise. Seasonal residual detectors, by contrast, are nearly universal across periodicity-confidence levels: the prompt's worked example is itself a seasonal series and its guidelines suggest seasonal decomposition, so their presence reflects the scaffold rather than the profile. Their scale, however, tracks the profile: among the $32.5\%$ of programs whose seasonal columns carry a numeric period tag, the tag coincides with a period reported in the profile's decomposition, FFT, or autocorrelation fields in $99.4\%$ of cases. Series 551 (YAHOO) illustrates the pattern. The program header restates the profile (seasonal strength $0.997$, dominant period $\approx 100$--$104$, negative kurtosis indicating bimodal plateaus), and the program emits \texttt{phase\_resid\_z\_p100}, \texttt{phase\_resid\_z\_p104}, and \texttt{stl\_resid\_z\_p104} alongside local contextual residuals and the supplied shape primitives.

\begin{table}[ht]
\centering
\caption{Share of retained Eval-350 Opus programs (three runs, $n=1{,}050$) containing at least one compiler-written column of the indicated family, by prefix-profile condition.}
\label{tab:profile-conditioning}
\small
\begin{tabular}{lllc}
\toprule
Profile field & Condition & Compiler-written family & Programs \\
\midrule
Periodicity confidence & low    & seasonal / cycle residual & $88.9\%$ \\
                       & medium & seasonal / cycle residual & $99.6\%$ \\
                       & high   & seasonal / cycle residual & $99.6\%$ \\
\midrule
Change points in prefix & $0$       & level / change-point & $67.6\%$ \\
                        & $1$--$4$  & level / change-point & $95.7\%$ \\
                        & $\ge 5$   & level / change-point & $94.1\%$ \\
\midrule
Prefix quantiles & $p_{25}=p_{75}$    & activity-rate / run-length & $84.3\%$ \\
                 & $p_{25}\neq p_{75}$ & activity-rate / run-length & $12.6\%$ \\
\bottomrule
\end{tabular}
\end{table}

\subsection{Per-Dataset Comparison with the Canonical Program}\label{app:per-dataset}

Table~\ref{tab:per-dataset} reports Eval-350 Average VUS-PR by source dataset for Opus-compiled programs (three-run mean) and the Canonical Program under the shared $\alpha=0.50$ fusion rule. The compiled advantage is broad but not uniform: it is largest on finance, synthetic, and server-monitoring datasets (Stock, MGAB, Exathlon, SMD) and most negative on three physiological-signal datasets (OPPORTUNITY, MITDB, LTDB), where the Canonical Program is already strong.

\FloatBarrier
\begin{table}[ht]
\centering
\caption{Per-dataset Average VUS-PR on Eval-350 under shared $\alpha=0.50$ fusion. Opus is the three-run mean; $\Delta$ is Opus minus Canonical.}
\label{tab:per-dataset}
\small
\setlength{\tabcolsep}{4.0pt}
\begin{tabular}{lrccc@{\hspace{1.8em}}lrccc}
\toprule
Dataset & $n$ & Opus & Canon. & $\Delta$ & Dataset & $n$ & Opus & Canon. & $\Delta$ \\
\midrule
Stock    &  8 & 0.770 & 0.626 & $+0.144$ & Daphnet     &  1 & 0.460 & 0.426 & $+0.034$ \\
MGAB     &  8 & 0.272 & 0.146 & $+0.127$ & CATSv2      &  1 & 0.364 & 0.332 & $+0.032$ \\
Exathlon & 30 & 0.773 & 0.655 & $+0.118$ & MSL         &  7 & 0.465 & 0.437 & $+0.029$ \\
SMD      & 33 & 0.623 & 0.512 & $+0.111$ & NAB         & 23 & 0.381 & 0.372 & $+0.010$ \\
WSD      & 20 & 0.323 & 0.242 & $+0.081$ & SMAP        & 17 & 0.700 & 0.690 & $+0.009$ \\
NEK      &  8 & 0.492 & 0.428 & $+0.065$ & Power       &  1 & 0.432 & 0.425 & $+0.007$ \\
IOPS     & 15 & 0.351 & 0.290 & $+0.061$ & SWaT        &  1 & 0.626 & 0.634 & $-0.008$ \\
YAHOO    & 30 & 0.763 & 0.711 & $+0.053$ & SED         &  2 & 0.844 & 0.856 & $-0.012$ \\
TODS     & 13 & 0.886 & 0.839 & $+0.046$ & TAO         &  2 & 0.939 & 0.951 & $-0.013$ \\
SVDB     & 18 & 0.634 & 0.591 & $+0.043$ & OPPORTUNITY & 27 & 0.307 & 0.369 & $-0.062$ \\
UCR      & 70 & 0.484 & 0.447 & $+0.037$ & MITDB       &  7 & 0.452 & 0.520 & $-0.068$ \\
         &    &       &       &          & LTDB        &  8 & 0.524 & 0.595 & $-0.071$ \\
\bottomrule
\end{tabular}
\end{table}
\FloatBarrier

\subsection{Compilation Reliability and Runtime}\label{app:runtime}

Across three Eval-350 compilations, LLMDP-U retained all $1{,}050$ requested detector programs within ten generation attempts. The median number of attempts was $2$ (IQR $1$--$4$), and $392$ programs ($37.3\%$) compiled on the first attempt.

\begin{figure}[H]
\centering
\includegraphics[width=0.92\textwidth]{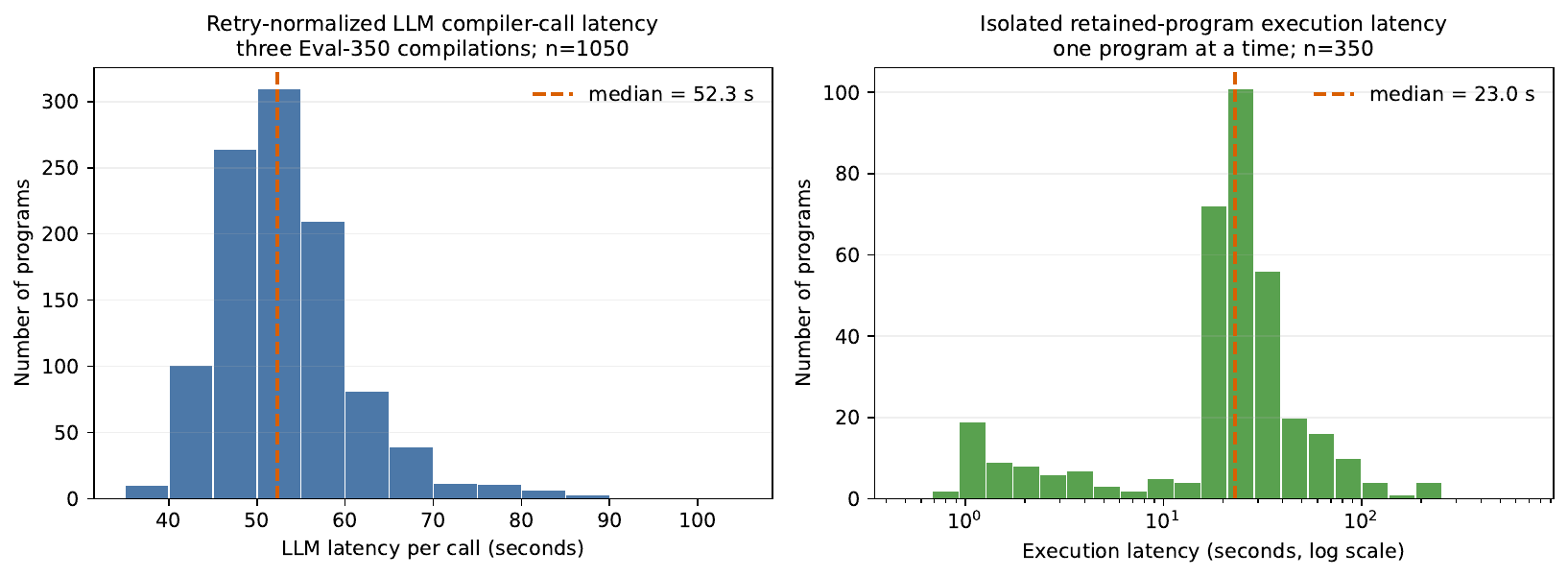}
\caption{LLM generation and numerical execution latency. Left: retry-normalized Claude Opus 5 generation latency across $1{,}050$ programs from three Eval-350 compilations. Right: isolated numerical execution latency for all $350$ retained programs, replayed sequentially with one outer worker. The execution axis is logarithmic.}
\label{fig:operational-latency}
\end{figure}

Cumulative LLM generation sums model-call latency across outer attempts and excludes profiling, validation, and detector execution. Table~\ref{tab:runtime-summary} summarizes compilation reliability and runtime, and Figure~\ref{fig:operational-latency} shows the corresponding latency distributions.

\FloatBarrier
\begin{table}[ht]
\centering
\caption{Compilation reliability and runtime summary.}
\label{tab:runtime-summary}
\small
\setlength{\tabcolsep}{3.5pt}
\begin{tabular}{lccc}
\toprule
Measurement & Scope & Median (IQR) & 95th percentile \\
\midrule
Generation attempts & $3\times$ Eval-350 & $2\;(1\text{--}4)$ & 9 \\
Cumulative LLM generation & $3\times$ Eval-350 & $113.0\;(58.4\text{--}213.6)$ s & 437.4 s \\
Retry-normalized LLM call & $3\times$ Eval-350 & $52.3\;(48.0\text{--}57.0)$ s & 66.8 s \\
Numerical execution & Eval-350 isolated replay ($n=350$) & $23.0\;(18.1\text{--}31.5)$ s & 81.6 s \\
\bottomrule
\end{tabular}
\end{table}
\FloatBarrier

To isolate per-program latency from cross-program contention, we replayed all $350$ retained programs sequentially on an AWS m7i.24xlarge instance with 96 vCPUs and 384 GiB of memory, using one outer worker and one active program at a time. The execution environment exposed 96 Numba threads to each program, while BLAS thread pools were restricted to one thread. Timings include input serialization, process startup, detector computation, and output parsing, but exclude compilation and validation. All programs completed. Median latency was $23.0$ seconds (IQR $18.1\text{--}31.5$), the 95th percentile was $81.6$ seconds, and the maximum was $239.2$ seconds. The complete replay required $2.84$ hours of wall time.

\subsection{Fusion Selection on Tuning-48}\label{app:fusion-selection}

LLMDP-U selects both fusion components exclusively on Tuning-48 and holds them fixed for Eval-350. Table~\ref{tab:pooling} compares aggregation rules with PostShare disabled: global top-$\lceil\sqrt{M}\rceil$ mean achieves $0.5428$ Average VUS-PR, outperforming the strongest fixed-$k$ alternative at $0.5082$. Table~\ref{tab:postshare} then fixes this aggregation rule and varies the PostShare coefficient; $\alpha=0.50$ gives the highest three-run mean of $0.5646\pm0.0144$.

\FloatBarrier
\begin{table}[H]
\begin{minipage}[t]{0.51\textwidth}
\vspace{0pt}
\centering
\caption{Aggregation selection on Tuning-48.}
\label{tab:pooling}
\small
\begin{tabular}{lc}
\toprule
Aggregation rule & Average VUS-PR \\
\midrule
Rank maximum & 0.3095 \\
Rank mean & 0.3859 \\
Top-2 mean & 0.4322 \\
Top-3 mean & 0.4816 \\
Top-4 mean & 0.5082 \\
\bfseries\boldmath Global top-$\lceil\sqrt{M}\rceil$ mean & \bfseries\boldmath 0.5428 \\
\bottomrule
\end{tabular}
\end{minipage}
\hfill
\begin{minipage}[t]{0.46\textwidth}
\vspace{0pt}
\centering
\caption{PostShare selection on Tuning-48.}
\label{tab:postshare}
\small
\begin{tabular}{lc}
\toprule
$\alpha$ & Average VUS-PR \\
\midrule
0.00 & $0.5428\pm0.0058$ \\
0.25 & $0.5645\pm0.0115$ \\
\bfseries\boldmath 0.50 & \bfseries\boldmath $0.5646\pm0.0144$ \\
0.75 & $0.5634\pm0.0141$ \\
1.00 & $0.5568\pm0.0241$ \\
\bottomrule
\end{tabular}
\end{minipage}
\end{table}
\FloatBarrier

\FloatBarrier
\FloatBarrier

\end{document}